\documentclass[10pt,twocolumn,a4paper]{article}
\usepackage{fontspec}
\usepackage[a4paper,textwidth=17.4cm,textheight=25cm,columnsep=0.8cm,centering,headheight=0pt,headsep=0pt,footskip=24pt]{geometry}
\usepackage{amsmath,amssymb,mathtools}
\usepackage{booktabs,multirow,array,makecell}
\usepackage[table]{xcolor}
\usepackage{graphicx}
\usepackage{placeins}
\usepackage{caption}
\usepackage[numbers,sort&compress]{natbib}
\usepackage{titlesec}
\usepackage{fancyhdr}
\definecolor{LinkNavy}{HTML}{1F4E9E}
\definecolor{OursRow}{HTML}{E9EEF5}
\usepackage[colorlinks=true,linkcolor=LinkNavy,citecolor=LinkNavy,urlcolor=LinkNavy,bookmarksopen=true]{hyperref}

\titleformat{\section}{\fontsize{12}{14}\selectfont\bfseries}{\thesection.}{0.5em}{}
\titleformat{\subsection}{\fontsize{10.5}{12.5}\selectfont\bfseries}{\thesubsection.}{0.5em}{}
\titleformat{\paragraph}[runin]{\normalsize\bfseries}{}{0pt}{}[.]
\titlespacing*{\section}{0pt}{11pt plus 3pt minus 2pt}{5pt plus 1pt}
\titlespacing*{\subsection}{0pt}{8pt plus 2pt minus 1pt}{3.5pt plus 1pt}
\titlespacing*{\paragraph}{0pt}{4pt plus 1.5pt minus 1pt}{0.55em}
\AtBeginDocument{%
  \setlength{\abovedisplayskip}{5.5pt plus 2pt minus 2pt}%
  \setlength{\belowdisplayskip}{5.5pt plus 2pt minus 2pt}%
  \setlength{\abovedisplayshortskip}{3pt plus 2pt}%
  \setlength{\belowdisplayshortskip}{4pt plus 2pt minus 1pt}}

\newcommand{\tabnote}[1]{\par\vspace{2.5pt}{\raggedright\fontsize{8}{9.4}\selectfont #1\par}}

\newcommand{\tabfont}{\fontsize{8.5}{10.9}\selectfont}
\newcommand{\tabpad}{\hspace{4pt}}
\newcolumntype{M}{w{l}{75pt}}\newcolumntype{V}{w{l}{41pt}}%
\newcommand{\nores}{\textcolor{black!75}{--}}
\newcommand{\noresr}{\nores\hspace*{8pt}}%

\makeatletter
\newcommand{\oursrow}{\makebox[0pt][l]{\hspace*{-4pt}\textcolor{OursRow}{\rule[-\dp\@arstrutbox]{\linewidth}{\dimexpr\ht\@arstrutbox+\dp\@arstrutbox\relax}}}}
\makeatother
\newsavebox{\fitbox}
\newcommand{\fittab}[2]{\begingroup\setlength{\tabcolsep}{0pt}\global\setbox\fitbox\hbox{#2}\endgroup
  \setlength{\tabcolsep}{\dimexpr(\linewidth-\wd\fitbox)/(2*#1)\relax}#2}

\AtBeginDocument{\brokenpenalty=10000 }%
\AtBeginDocument{\hyphenation{CountABC}}%

\newenvironment{tightlist}{\begin{list}{\textbullet}{\setlength{\leftmargin}{1.1em}\setlength{\labelwidth}{0.7em}\setlength{\labelsep}{0.4em}\setlength{\itemindent}{0pt}
  \setlength{\topsep}{2.5pt}\setlength{\partopsep}{0pt}\setlength{\itemsep}{2pt plus 1pt}\setlength{\parsep}{0pt}}}{\end{list}}



\newsavebox{\supptable}
\newcommand{\fitsupptable}{\ifdim\wd\supptable>\linewidth\resizebox{\linewidth}{!}{\usebox{\supptable}}\else\usebox{\supptable}\fi}

\fancypagestyle{plain}{\fancyhf{}\fancyfoot[C]{\small\thepage}}

\newcommand{\paperbyline}{Kun Liu, Cheng Qian, Siqi Lin, Yunhao Qin, Qingru Zhang, Jun Sang\textsuperscript{*}}
\newcommand{\paperaffiliation}{School of Big Data \& Software Engineering, Chongqing University, Chongqing, 401331, China}
\newcommand{\papercontact}{\normalfont\textsuperscript{*}\,Corresponding author: \href{mailto:jsang@cqu.edu.cn}{\texttt{jsang@cqu.edu.cn}}}
\title{When Can Boxes Correct a Density Count?\\ Asymmetric Correction for Open-World Object Counting}
\author{\paperbyline\\\paperaffiliation\\\papercontact}
\date{}

\ifdefined\XeTeXversion
\makeatletter
\renewcommand{\@maketitle}{%
  {\centering
    \vspace*{2pt}{\fontsize{15}{19}\selectfont\bfseries When Can Boxes Correct a Density Count?\\Asymmetric Correction for Open-World Object Counting\par}\vspace{11pt}
    {\fontsize{11.5}{14}\selectfont \paperbyline\par}\vspace{3pt}
    {\fontsize{10}{12.5}\selectfont \paperaffiliation\par}\vspace{2pt}
    {\fontsize{9}{11}\selectfont\ttfamily \papercontact\par}\vspace{16pt}}}
\makeatother
  \renewenvironment{abstract}{\begin{center}{\fontsize{12}{14}\selectfont\bfseries Abstract}\end{center}\vspace{-3pt}\noindent\ignorespaces}{\par\vspace{2pt}}
\fi

\hypersetup{
  pdftitle={When Can Boxes Correct a Density Count? Asymmetric Correction for Open-World Object Counting},
  pdfauthor={Kun Liu, Cheng Qian, Siqi Lin, Yunhao Qin, Qingru Zhang, Jun Sang}
}

\ifdefined\XeTeXversion
  \newcommand{\putOnPage}[1]{#1}
  \newcommand{\putInFlow}[1]{}
  \newcommand{\startResults}[4]{\begin{tabular*}{#1}{#2}}
  \newcommand{\finishResults}{\end{tabular*}}
  \newcommand{\ablationPad}{&}
  \newcommand{\ablationLastPad}{\oursrow &}
  \newcommand{\ablationRules}{\cmidrule{2-5}\cmidrule{6-7}}
  \newcommand{\sigMark}{\rlap{$^{*}$}}
  \newcommand{\secondScore}[1]{\underline{#1}}
  \newcommand{\secondStyle}{underlined}
  \newcommand{\fourTimes}{$4\times$}
  \newcommand{\scaleChart}{\includegraphics[width=\columnwidth]{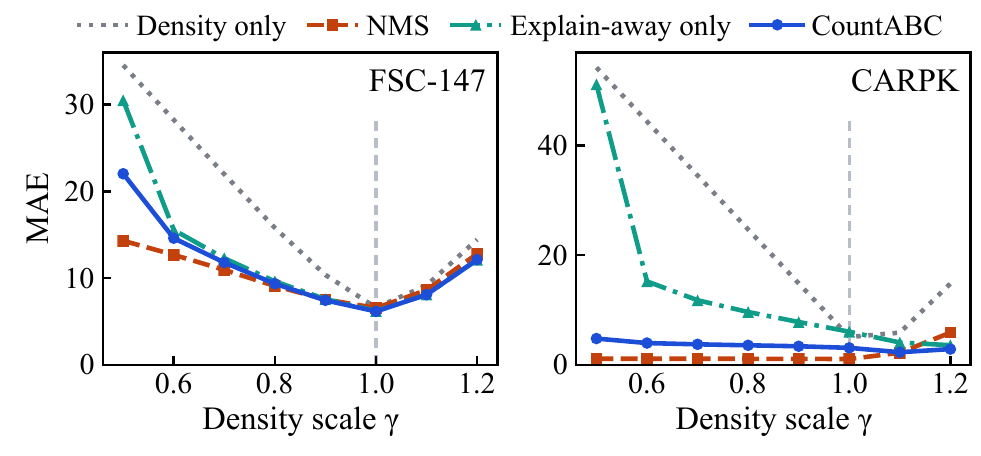}}
\else
  \newcommand{\putOnPage}[1]{}
  \newcommand{\putInFlow}[1]{#1}
  \renewcommand{\oursrow}{}
  \renewcommand{\nores}{--}
  \renewcommand{\noresr}{--}
  \renewcommand{\tabpad}{}
  \renewcommand{\tabfont}{}
  \renewcommand{\tabnote}[1]{\par{\raggedright\small #1\par}}
  \newcommand{\startResults}[4]{\normalsize\setlength{\tabcolsep}{#4pt}\begin{tabular}{#3}}
  \newcommand{\finishResults}{\end{tabular}}
  \newcommand{\ablationPad}{}
  \newcommand{\ablationLastPad}{}
  \newcommand{\ablationRules}{\cmidrule{1-4}\cmidrule{5-6}}
  \newcommand{\sigMark}{$^{*}$}
  \newcommand{\secondScore}[1]{\textit{#1}}
  \newcommand{\secondStyle}{in italics}
  \newcommand{\fourTimes}{4\texttimes{}}
  \newcommand{\scaleChart}{\includegraphics[width=\textwidth]{figs/fig4_scale.pdf}}
\fi

\begin{document}
\maketitle
\begin{abstract}
Open-world counting methods either integrate a density map or count detected boxes. Density maps remain accurate in crowded scenes but do not separate individual objects, whereas detectors localize objects but miss small and crowded ones. In this paper, we study how, and when, detected boxes can correct a density count. We propose CountABC (Counting with Asymmetric Box Correction), which trains a light density head on a frozen SAM~3 and lets density and boxes support each other. The density guides a quadtree that magnifies crowded regions, and it verifies the detected boxes through explain-away decoding, which accepts a box only if enough unexplained density remains inside it. Very confident boxes that fail this check can be restored. The selected boxes then correct the count of each region. They raise the count wherever they outnumber the density estimate, but lower it only where their number is stable across confidence thresholds. On FSC-147, this correction significantly reduces the counting error with both text prompts and visual exemplars, to a mean absolute error of 6.15 and 6.74. The boxes reach 46.77 and 49.01 AP on FSCD-147. With unchanged thresholds, the corrected count is also more accurate than either cue alone on ShanghaiTech~A and CARPK, where the density misses objects. On SKU-110K, where it counts far too many, the correction removes only a small part of the excess, and counting the boxes alone is more accurate.
\end{abstract}

\section{Introduction}\label{sec:intro}

Open-world object counting estimates the number of instances of an arbitrary category that is specified only at test time, by a class name or by a few visual exemplars~\cite{ranjan2021famnet,amininaieni2023countx,amininaieni2024countgd}. Existing methods follow two main routes. Density-based methods~\cite{lempitsky2010learning,djukic2023loca,liu2025countse} integrate a predicted density map. They remain accurate in crowded scenes, but the map does not tell individual objects apart. Detection-based methods~\cite{nguyen2022fscd,pelhan2024geco,amininaieni2026countgdpp} count predicted boxes and thus localize every counted object. However, a detector has a limited number of queries and loses small objects when the image is resized. The resulting gap is large. On whole images of the FSC-147 test set with text prompts, counting the boxes of SAM~3~\cite{carion2026sam3} gives a mean absolute error (MAE) of 22.89~\cite{owusu2026sam3count}, while a small density head trained on its features gives 9.58.

Density is nevertheless not always the better estimate. The first image of Fig.~\ref{fig:qualitative} shows 25 sauce bottles. The density integral is 31.2, while exactly 25 boxes remain after box selection at every confidence threshold from 0.3 to 0.7. In the crowded stall of Fig.~\ref{fig:mechanism}(b) the situation is reversed. The density integral is 49.22, and the number of boxes drops from 32 to 0 over the same thresholds. Hybrid counters usually combine the two cues according to crowdedness, keeping density in crowded regions and using detected or localized objects elsewhere~\cite{liu2019denet,liu2019raznet}. In our experiments this criterion hardly improves on density alone. We therefore decide for each region whether its boxes are reliable.

\newcommand{\printOverviewFigure}{%
\begin{figure*}[t]
\centering
\includegraphics[width=\textwidth]{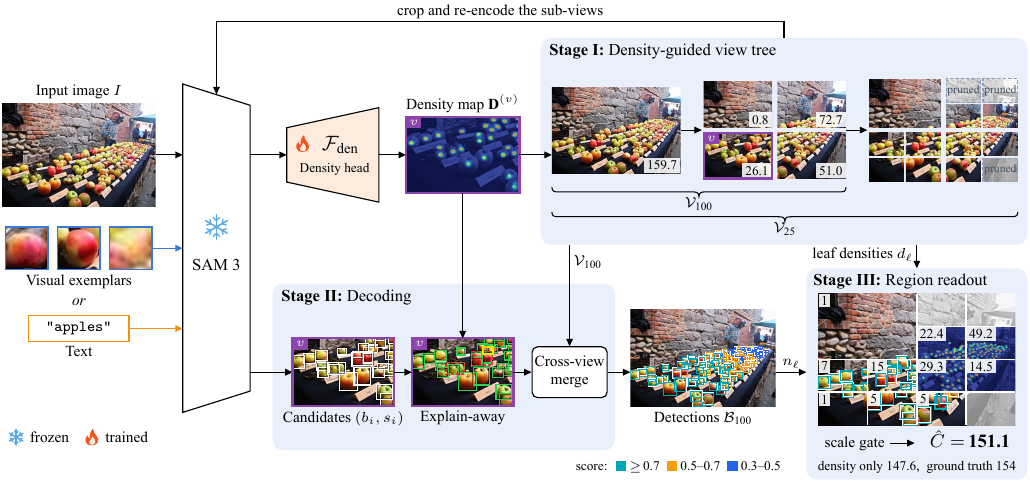}
\caption{\textbf{Overview of CountABC.} An image and a prompt (text or three visual exemplars) enter the frozen SAM~3. Only the density head $\mathcal{F}_{\text{den}}$ is trained. \textbf{Stage~I} splits every view whose density count exceeds $T$ into four sub-views and encodes them again. Corner numbers are density counts, and sub-views with fewer than 0.5 estimated objects are pruned. The tree $\mathcal{V}_{25}$ used for counting contains the smaller tree $\mathcal{V}_{100}$ used for detection. \textbf{Stage~II} selects boxes by explain-away decoding in each view, shown for the view $v$ framed in purple, merges the views into $\mathcal{B}_{100}$ and restores very confident boxes (yellow). \textbf{Stage~III} corrects the density count of each leaf with the number of boxes $n_\ell$ in it, and the scale gate combines the two trees. Tile numbers in Stage~III are corrected leaf counts. All images show real predictions.}
\label{fig:arch}
\end{figure*}%
}
\putOnPage{\printOverviewFigure}

To this end, we propose CountABC (Counting with Asymmetric Box Correction), which lets density decide which boxes to trust and then uses these boxes to correct the density count (Fig.~\ref{fig:arch}). A light density head is trained on the frozen SAM~3. It guides a quadtree that magnifies crowded regions, so that small objects become visible to both cues. Within each view, proposals are visited in descending order of confidence. A proposal is accepted only if the density inside it has not yet been explained by earlier boxes, and each accepted box removes one unit of density. We call this procedure explain-away decoding. Since the density may also miss an object, a rejected box is restored if its confidence is very high.

\putInFlow{\printOverviewFigure}

The selected boxes correct the count of each region asymmetrically. A verified box is direct evidence of an object, so the boxes may always raise a count that is too low. A missing box is weaker evidence, since the detector may simply have overlooked the object. The boxes may therefore lower a count only if their number is stable across confidence thresholds. On the FSC-147 test set, this correction reduces the MAE from 6.59 to 6.15 with text and from 7.21 to 6.74 with exemplars.

Since density verifies the very boxes that later correct it, the two cues are not independent. When the density is too low, correct boxes are rejected, and the remaining boxes agree with the low count. We call this a \emph{self-confirming error} and study it in detail on CARPK. It is the reason why we restore very confident boxes. Our contributions are as follows.
\begin{tightlist}
  \item We show that boxes should be checked against the density before they are used to correct it. On FSC-147, every such rule in our comparison, including an energy minimization adapted from~\cite{rodriguez2011density}, improves the count significantly with both prompt types, while no rule based on overlap alone does. We adopt explain-away decoding, which needs a single pass, and restore a rejected box only if it is very confident.
  \item We propose an asymmetric region readout, in which boxes freely raise the count of a region but lower it only when their number is stable. Both directions contribute significantly on FSC-147, and the readout needs no additional forward pass.
  \item We examine when the correction works. With unchanged thresholds, it significantly improves on the density count in seven of thirteen settings on eight datasets and is significantly worse in one. It can surpass both cues where the density misses objects, but it removes little of a large overcount. We also identify the self-confirming error behind the failure of the density check on CARPK, where restoring confident boxes reduces the MAE from 6.04 to 3.09.
\end{tightlist}

\section{Related Work}\label{sec:related}

\paragraph{Density-based and hybrid counting}
Density estimation~\cite{lempitsky2010learning} is the basis of most crowd counters~\cite{zhang2016mcnn,li2018csrnet,wang2020dmcount}. To handle large variations in density, S-DCNet~\cite{xiong2019sdcnet} divides crowded regions recursively, and PET~\cite{liu2023pet} allocates point queries with a quadtree. Other methods combine density with detection or localization. Idrees et al.~\cite{idrees2013multi} count dense crowds from head detections and texture cues, and measure the reliability of the detections by their consistency in scale and confidence. DecideNet~\cite{liu2018decidenet} learns spatial weights for the two estimates, and DENet~\cite{liu2019denet} detects isolated people and regresses density in crowds. RAZNet~\cite{liu2019raznet} zooms into dense regions and merges a density map and a localization map cell by cell, keeping density in crowded cells and averaging the two elsewhere. These methods weigh the two estimates by learned weights or by crowdedness. In contrast, we check every box against the density and let only the accepted and the very confident boxes change the count.

\newcommand{\printMechanismFigure}{%
\begin{figure*}[t]
\centering
\includegraphics[width=\textwidth]{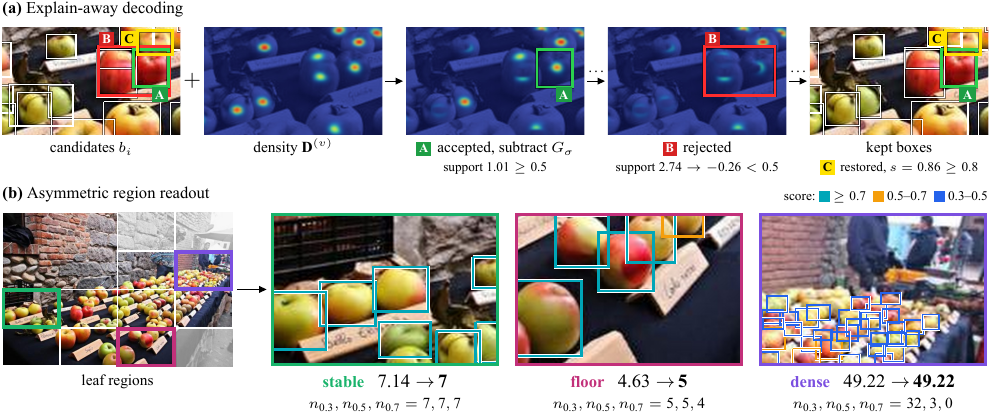}
\caption{\textbf{Stages~II and~III on a real image.} (a)~Proposals are visited in descending order of confidence. Three of them are highlighted, and the others are drawn in white. A has a support of 1.01, so it is accepted and a unit kernel $G_\sigma$ is subtracted. The objects inside B have already been explained by earlier boxes. Its support falls from 2.74 on the original density to $-0.26$, and it is rejected. C was also rejected, although it contains an apple, and is restored because of its high score. (b)~White lines are the leaves of $\mathcal{V}_{25}$, and gray tiles are pruned. Each leaf is shown with its density count and its corrected count. A leaf takes the box count if this count is stable across thresholds. Otherwise it takes the larger of density and box count, which either raises the estimate (floor) or keeps the density (dense).}
\label{fig:mechanism}
\end{figure*}%
}
\putOnPage{\printMechanismFigure}

\paragraph{Open-world counting}
Exemplar-based methods match visual exemplars to image regions~\cite{ranjan2021famnet,djukic2023loca,lu2018gmn,liu2022countr,wang2024cacvit} or condition a diffusion model on them~\cite{sustar2026codi}. Recent work enriches the exemplar set~\cite{liu2026dynexample,wang2026vlcounting} or replaces boxes by clicks~\cite{aifi2026click}. Text-based methods align a class description with visual features~\cite{amininaieni2023countx,liu2025countse,jiang2023clipcount,kang2024vlcounter,dai2024groundingrec,qian2025t2icount,zhang2026countsepp,zhang2026qica}. DualCount~\cite{ngo2026dualcount} also couples density with predicted object centers, but does so in the training loss, where each object is encouraged to account for one unit of density. Detection-based methods return boxes as well. C-DETR~\cite{nguyen2022fscd} introduced FSCD-147 and FSCD-LVIS for joint counting and detection, and PseCo~\cite{huang2024pseco}, GeCo~\cite{pelhan2024geco}, TMR~\cite{jo2025tmr} and GeCo2~\cite{pelhan2026geco2} build on segmentation backbones. CountGD~\cite{amininaieni2024countgd} and CountGD++~\cite{amininaieni2026countgdpp} extend Grounding DINO~\cite{liu2024groundingdino} with exemplars, exclusion prompts and generated exemplars, and CountVid~\cite{amininaieni2026countvid} addresses video. DAVE~\cite{pelhan2024dave} is closest to our work. It verifies candidate boxes by clustering and removes the density of the outliers, so its count can only decrease, whereas our boxes can also raise it. PairTally~\cite{nguyen2025pairtally}, CountEx~\cite{huang2026countex} and MUCCA~\cite{pacini2026mucca} show that several categories in one image remain hard to separate.

\paragraph{Foundation models and image tiling}
Promptable segmentation models~\cite{carion2026sam3,kirillov2023sam,ravi2025sam2} and open-vocabulary detectors~\cite{liu2024groundingdino,fu2025llmdet} provide features and proposals for unseen categories. CountZES~\cite{siddiqui2025countzes}, AdaCount~\cite{siddiqui2026adacount} and SAM3Count~\cite{owusu2026sam3count} use such models to count without training, and SAM3Count tiles an image according to its detection statistics. For small objects, SAHI~\cite{akyon2022sahi} slices images uniformly, ClusDet~\cite{yang2019clusdet} and DMNet~\cite{li2020dmnet} select crops from spatial cues, and Becker et al.~\cite{becker2026sliced} compare slicing with higher input resolution. Our view tree splits a region according to its density, and one tree serves both counting and detection.

\paragraph{Box selection in crowds}
Suppression by overlap removes correct boxes when objects are close to each other. Adaptive NMS~\cite{liu2019adaptivenms} and DG-NMS~\cite{zhao2025dgnms} therefore adapt the overlap threshold to density, and DG-NMS also lowers the density around each accepted box. Crowd Hat~\cite{wu2023crowdhat} sets the threshold of each region from the outputs of the detector. Rodriguez et al.~\cite{rodriguez2011density} activate person detections greedily until Gaussian windows placed on them reproduce an estimated crowd density. Cholakkal et al.~\cite{cholakkal2019object} prefer object proposals in which the density sums to one, Ma et al.~\cite{ma2015small} recover small instances from density maps by integer programming, and Barinova et al.~\cite{barinova2010hough} explain away the Hough votes of accepted objects. Most of these methods aim at better localization. We share the idea that a box should be supported by the density, but use the selected boxes to correct the count.

\section{Method}\label{sec:method}

\subsection{Overview}\label{sec:method-overview}

Given an image $I$ and a prompt $P$, which is either a class name or three exemplar boxes, CountABC predicts a count $\hat C$ and a set of scored boxes $\mathcal{B}=\{(b_j,s_j)\}$. As shown in Fig.~\ref{fig:arch}, it consists of three stages. Stage~I builds a tree of magnified views, Stage~II selects boxes in each view and merges them, and Stage~III uses them to correct the count.

\paragraph{Backbone}
We use SAM~3 with frozen weights. For a view resized to $1008\times1008$, it provides an encoder memory $\mathbf{M}\in\mathbb{R}^{256\times72\times72}$, semantic logits $\mathbf{S}\in\mathbb{R}^{288\times288}$ and $Q=200$ proposals. The score of proposal $i$ is $s_i=\mathrm{sig}(z_i)\,\mathrm{sig}(p)$, where $\mathrm{sig}$ is the sigmoid, $z_i$ is the query logit and $p$ is the presence logit of the view. Most magnified views do not contain the exemplars. We therefore encode the exemplars once on the whole image, together with the placeholder word ``visual'', and reuse the resulting prompt tokens in every view.

\paragraph{Density head}
The head $\mathcal{F}_{\text{den}}$ maps $(\mathbf{M},\mathbf{S})$ to a non-negative grid $\hat{\mathbf{D}}\in\mathbb{R}_{\ge0}^{G\times G}$ with $G=144$. It applies a GroupNorm (32 groups) and two $3\times3$ Conv--GroupNorm--GELU blocks of width 256 to $\mathbf{M}$, upsamples the result by a factor of two, and concatenates it with $\mathrm{sig}(\mathbf{S})$ pooled to the same size. Two further blocks of width 128 and a $1\times1$ Conv--ReLU layer produce the output. The head has 1.63M parameters and is shared by both prompt types. The density is $\mathbf{D}=\hat{\mathbf{D}}/\alpha$ with $\alpha=100$. For training, the annotated points inside a view are smoothed by a truncated Gaussian with $\sigma=1$ cell, and the resulting target $\mathbf{D}^*$ is rescaled so that its sum equals the number of points $y$. We minimize
\begin{equation}
\mathcal{L}=\tfrac{1}{G^2}\big\|\hat{\mathbf{D}}-\alpha\mathbf{D}^*\big\|_2^2+\lambda_c\,\frac{\big|\mathbf{1}^{\!\top}\hat{\mathbf{D}}\mathbf{1}/\alpha-y\big|}{y+1},
\label{eq:loss}
\end{equation}
where the second term is a relative count error, $\mathbf{1}^{\!\top}\hat{\mathbf{D}}\mathbf{1}$ sums all cells and $\lambda_c=1$.

\subsection{Stage I: Density-Guided View Tree}\label{sec:method-tree}

Small objects are lost when a large image is resized to the input size of the backbone. We therefore magnify the regions in which the density is high. A view $v$ consists of a core $\Omega_v$ and a crop that extends the core by 15\% on each side. The cores of sibling views do not overlap, so every location is counted in one sibling only, while the larger crop provides context. Let $d(v)$ be the density integral over the core. Starting from the whole image, a view is split into four equal quadrants if
\begin{equation}
d(v)>T ,
\label{eq:split}
\end{equation}
provided that the depth of the tree does not exceed 3 and the shorter side of a child core has at least 80 pixels. The whole image is also split if its longer side exceeds 1008 pixels. A child $u$ is encoded only if its parent assigns it a mass $d_{\text{pa}}(u)\ge0.5$. Otherwise it is pruned, and the parent keeps its mass.

Counting and detection favor different thresholds. Counting already benefits from magnification at moderate densities, but detection suffers when objects are cut at the borders of the views. We use $T=25$ for counting, chosen for the density count on a subset of the validation images, and $T=100$ for detection, chosen by the validation AP. Every view that is split at $T=100$ is also split at $T=25$, so $\mathcal{V}_{100}\subseteq\mathcal{V}_{25}$ and one tree serves both tasks. Let $\mathcal{C}_T(v)$ be the encoded children of $v$. The \emph{density-only} count at scale $T$ is
\begin{equation}
C_{\text{den}}(T)=\sum_{v\in\mathcal{V}_T}\Big(d(v)-\sum_{u\in\mathcal{C}_T(v)}d_{\text{pa}}(u)\Big),
\label{eq:den-readout}
\end{equation}
so that each magnified view replaces the estimate that its parent made for the same area.

\subsection{Stage II: Explain-Away Decoding}\label{sec:method-ccd}

Suppression by overlap cannot tell a duplicate box from a neighboring object. We instead ask whether a box explains density that no earlier box has explained (Fig.~\ref{fig:mechanism}(a)). Within a view, we initialize the residual density as $\mathbf{R}\leftarrow\mathbf{D}^{(v)}$ and visit the proposals in descending order of $s_i$. Let $G_\sigma$ be a discrete Gaussian of unit mass, placed at the center of box $b_i$ and as wide as the training targets. The box is accepted if
\begin{equation}
\frac{\mathrm{Mass}(\mathbf{R},b_i)}{\max\!\big(\mathrm{Mass}(G_\sigma,b_i),10^{-6}\big)}\ge\tau_{\text{acc}}=0.5 ,
\label{eq:explain-away}
\end{equation}
where $\mathrm{Mass}(\cdot,b)$ integrates a map over $b$, weighting partly covered cells by the covered fraction. We call the left-hand side the \emph{support} of the box. If the box is accepted, one object is removed from the residual, $\mathbf{R}\leftarrow\mathbf{R}-G_\sigma$. If it is rejected, $\mathbf{R}$ does not change, and the score of the box is multiplied by $10^{-3}$. A rejected box thus falls below all counting thresholds but still enters the AP evaluation at its reduced score. The residual is not clipped, so the support of later boxes can become negative.

Equation~\eqref{eq:explain-away} has a simple interpretation. Let $m_i=\mathrm{Mass}(\mathbf{R},b_i)$ and $g_i=\mathrm{Mass}(G_\sigma,b_i)$. For $g_i\ge10^{-6}$, the condition holds exactly when $(m_i-g_i)^2\le m_i^2$, that is, when subtracting the kernel does not increase the magnitude of the residual mass inside the box. The denominator accounts for small boxes that contain only part of the kernel. Each proposal is tested only once, and this test needs no overlap threshold.

The boxes of all views in $\mathcal{V}_{100}$ are then merged into $\mathcal{B}_{100}$. A box belongs to the leaf of $\mathcal{V}_{100}$ that contains its center. A parent view also keeps its box if the crop of the child at this center, extended by 2 pixels, cannot enclose the box. We drop boxes of a sub-view that come within 2 pixels of a crop border inside the image and apply NMS with an IoU threshold of 0.5 only between boxes from different views.

The density may also miss an object that the detector sees clearly. We therefore restore every rejected box in $\mathcal{B}_{100}$ whose original score is at least 0.8 and whose IoU with every accepted box scored at least 0.3 is at most 0.5, such as box C in Fig.~\ref{fig:mechanism}(a). Restored boxes regain their original score and suppress each other at the same IoU. Both thresholds are chosen on the FSC-147 validation set.

\putInFlow{\printMechanismFigure}

\subsection{Stage III: Asymmetric Region Readout}\label{sec:method-region}

Let $\ell$ be a leaf area of the tree with density count $d_\ell$, and let $n_t(\ell)$ be the number of boxes in $\mathcal{B}_{100}$ whose center lies in $\ell$ and whose score is at least $t$. With the readout thresholds 0.3, 0.5 and 0.7, we define the corrected count of the leaf as
\begin{equation}
c_\ell=
\begin{cases}
n_{0.5} & \text{if } n_{0.3}=n_{0.7}\in[3,199],\\
\max(d_\ell,\,n_{0.5}) & \text{otherwise,}
\end{cases}
\label{eq:region-rule}
\end{equation}
where we omit the argument $\ell$ of the box counts. The rule combines two corrections (Fig.~\ref{fig:mechanism}(b)), which we refer to together as the \emph{box correction}. The \emph{floor} $\max(d_\ell,n_{0.5})$ raises the estimate wherever there are more boxes than density. The \emph{downward revision} replaces a larger density by the number of boxes, but only in stable leaves, in which no accepted box has a score between the two thresholds. For the three leaves shown in Fig.~\ref{fig:mechanism}(b), the rule changes 7.14 to 7 and 4.63 to 5, and it keeps 49.22 in the crowded leaf.

The corrections are added to the density count at each scale,
\begin{equation}
C_{\text{reg}}(T)=C_{\text{den}}(T)+\sum_{\ell\in\mathcal{L}_T}(c_\ell-d_\ell),
\label{eq:scale-reg}
\end{equation}
where $\mathcal{L}_T$ is the set of leaf areas of $\mathcal{V}_T$. Pruned areas keep their density. Finally, a \emph{scale gate} combines the two trees. In crowded images with $C_{\text{den}}(25)\ge200$, we use the finer tree, $\hat C=C_{\text{reg}}(25)$. Otherwise we average the two scales, $\hat C=\tfrac12\big(C_{\text{reg}}(25)+C_{\text{reg}}(100)\big)$, to limit overcounting in the magnified views. The readout thresholds and the gate value were chosen on the validation set and on held-out predictions for the training images, and they are the same for both prompt types and all datasets. The upper bound of 199 excludes leaves where the 200 queries of SAM~3 may have run out, and it would change with another backbone. Stage~III only changes the count and needs no further forward pass.

\section{Experiments}\label{sec:exp}

\newcommand{\printCountingTable}{%
\begin{table}[t]
\centering
\caption{\textbf{Counting on FSC-147} (lower is better). The best result is in bold and the second best is \secondStyle{}.}
\label{tab:main-count}
\tabfont
\fontsize{8.5}{12}\selectfont
\setlength{\tabcolsep}{1.5pt}
\startResults{\linewidth}{@{\tabpad}M@{}V@{\extracolsep{\fill}}r@{\extracolsep{0pt}\hspace{6pt}}r@{\extracolsep{\fill}\hspace{4pt}}r@{\extracolsep{0pt}\hspace{6pt}}r@{\tabpad}}{llrrrr}{7}
\toprule
 & & \multicolumn{2}{c}{Validation} & \multicolumn{2}{c}{Test} \\
\cmidrule{3-4}\cmidrule{5-6}
Method & Venue & MAE & RMSE & MAE & RMSE \\
\midrule
\multicolumn{6}{@{\tabpad}l}{\textit{Text prompts}} \\
SAM~3~\cite{carion2026sam3}$^{\dagger}$ & ICLR'26 & 23.70 & 98.72 & 22.89 & 144.80 \\
CountGD~\cite{amininaieni2024countgd} & NeurIPS'24 & 12.14 & 47.51 & 14.76 & 120.42 \\
SAM3Count-ft~\cite{owusu2026sam3count} & CVPRW'26 & 14.34 & 59.04 & 13.02 & 86.42 \\
QICA~\cite{zhang2026qica} & CVPR'26 & 12.98 & 56.35 & 12.41 & 97.28 \\
T2ICount~\cite{qian2025t2icount} & CVPR'25 & 13.78 & 58.78 & 11.76 & 97.86 \\
CAD-GD~\cite{wang2025cadgd} & CVPR'25 & 9.30 & 40.96 & 10.35 & 86.88 \\
GroundingREC~\cite{dai2024groundingrec} & CVPR'24 & 10.06 & 58.62 & 10.12 & 107.19 \\
CountGD++~\cite{amininaieni2026countgdpp}$^{\ddagger}$ & CVPR'26 & \noresr & \noresr & 8.39 & \textbf{27.03} \\
CountSE++~\cite{zhang2026countsepp} & TCSVT'26 & \secondScore{8.43} & \secondScore{37.86} & 7.85 & 86.83 \\
CountSE~\cite{liu2025countse} & ICCV'25 & 8.51 & 54.93 & \secondScore{7.84} & 82.99 \\
\oursrow\textbf{CountABC} & Ours & \textbf{6.41} & \textbf{30.14} & \textbf{6.15} & \secondScore{75.32} \\
\midrule
\multicolumn{6}{@{\tabpad}l}{\textit{Visual exemplars}} \\
SAM~3~\cite{carion2026sam3}$^{\dagger}$ & ICLR'26 & \noresr & \noresr & 22.38 & 142.59 \\
LOCA~\cite{djukic2023loca} & ICCV'23 & 10.24 & 32.56 & 10.79 & 56.97 \\
CACViT~\cite{wang2024cacvit} & AAAI'24 & 10.63 & 37.95 & 9.13 & 48.96 \\
DAVE~\cite{pelhan2024dave} & CVPR'24 & 8.91 & \secondScore{28.08} & 8.66 & \secondScore{32.36} \\
CountGD~\cite{amininaieni2024countgd} & NeurIPS'24 & \secondScore{7.46} & 29.54 & 8.31 & 91.05 \\
GeCo~\cite{pelhan2024geco} & NeurIPS'24 & 9.52 & 43.00 & 7.91 & 54.28 \\
GeCo2~\cite{pelhan2026geco2} & AAAI'26 & 9.40 & 33.28 & 7.64 & 39.39 \\
CountGD++~\cite{amininaieni2026countgdpp}$^{\ddagger}$ & CVPR'26 & \noresr & \noresr & \secondScore{6.43} & 32.73 \\
CoDi~\cite{sustar2026codi} & TIP'26 & 8.21 & 35.67 & \textbf{5.74} & \textbf{30.99} \\
\oursrow\textbf{CountABC} & Ours & \textbf{5.12} & \textbf{27.20} & 6.74 & 79.51 \\
\bottomrule
\finishResults
\tabnote{$^{\dagger}$~Pretrained model used without further training. $^{\ddagger}$~Uses commercial super-resolution for the densest images. SAM3Count-ft is fine-tuned on FSCD-147. A dash marks an unavailable result.}
\end{table}%
}
\putOnPage{\printCountingTable}

\newcommand{\printDetectionTable}{%
\begin{table}[t]
\centering
\caption{\textbf{Detection on FSCD-147 test.} Only methods that return boxes are listed. Marks are as in Table~\ref{tab:main-count}.}
\label{tab:main-det}
\tabfont
\startResults{\linewidth}{@{\tabpad}M@{}V@{\extracolsep{\fill}}rr@{\tabpad}}{llrr}{8}
\toprule
Method & Venue & AP\,$\uparrow$ & AP$_{50}$\,$\uparrow$ \\
\midrule
\multicolumn{4}{@{\tabpad}l}{\textit{Text prompts}} \\
DAVE$_{\text{prm}}$~\cite{pelhan2024dave} & CVPR'24 & 18.50 & 50.24 \\
CountGD-Box~\cite{amininaieni2026countvid} & AAAI'26 & 30.44 & 61.56 \\
CountGD++~\cite{amininaieni2026countgdpp}$^{\ddagger}$ & CVPR'26 & 38.93 & \secondScore{71.35} \\
SAM~3~\cite{carion2026sam3}$^{\dagger}$ & ICLR'26 & 41.07 & 65.17 \\
PseCo~\cite{huang2024pseco} & CVPR'24 & \secondScore{41.14} & 69.03 \\
\oursrow\textbf{CountABC} & Ours & \textbf{46.77} & \textbf{77.90} \\
\midrule
\multicolumn{4}{@{\tabpad}l}{\textit{Visual exemplars}} \\
C-DETR~\cite{nguyen2022fscd} & ECCV'22 & 22.66 & 50.57 \\
DAVE~\cite{pelhan2024dave} & CVPR'24 & 26.81 & 62.82 \\
CountGD++~\cite{amininaieni2026countgdpp}$^{\ddagger}$ & CVPR'26 & 38.88 & 73.05 \\
GeCo~\cite{pelhan2024geco} & NeurIPS'24 & 43.42 & 75.06 \\
PseCo~\cite{huang2024pseco} & CVPR'24 & 43.53 & 74.64 \\
TMR~\cite{jo2025tmr} & ICCV'25 & 44.43 & 73.83 \\
SAM~3~\cite{carion2026sam3}$^{\dagger}$ & ICLR'26 & 44.48 & 69.47 \\
GeCo2~\cite{pelhan2026geco2} & AAAI'26 & \secondScore{46.81} & \secondScore{75.89} \\
\oursrow\textbf{CountABC} & Ours & \textbf{49.01} & \textbf{79.66} \\
\bottomrule
\finishResults
\end{table}%
}
\putOnPage{\printDetectionTable}

\subsection{Experimental Setup}\label{sec:exp-setup}

\paragraph{Datasets}
FSC-147~\cite{ranjan2021famnet} contains 3,659 training, 1,286 validation and 1,190 test images with 89, 29 and 29 disjoint classes, and FSCD-147~\cite{nguyen2022fscd} adds bounding boxes to its validation and test sets. We also evaluate on ShanghaiTech~A and~B~\cite{zhang2016mcnn} (182 and 316 test images), CARPK and PUCPR+~\cite{hsieh2017carpk} (459 and 25 images), SKU-110K~\cite{goldman2019sku} (2,936 images), the unseen split of FSCD-LVIS~\cite{nguyen2022fscd} (2,242 images, 339 classes), PairTally~\cite{nguyen2025pairtally} (681 images with two counting tasks each) and MUCCA~\cite{pacini2026mucca} (200 images with two to seven annotated categories, each counted separately). The text prompt is the class name, and the visual exemplars are the first three annotated boxes, used without text. Two test images of FSC-147 are known to have wrong prompts~\cite{amininaieni2024countgd}, and we keep them unchanged. Note that FSC-147 is among the image sources used to train SAM~3~\cite{carion2026sam3}, so the split into disjoint classes is guaranteed only for our density head.

\paragraph{Metrics}
On FSC-147, counts are compared with the annotated points and detections with the boxes of FSCD-147, and the two do not always agree in number. Counting is evaluated by the MAE and the root mean squared error (RMSE), and detection by COCO AP and AP$_{50}$ with up to 10,000 boxes per image, as in~\cite{pelhan2026geco2}. For the main gains we report 95\% confidence intervals in brackets, obtained by a paired bootstrap with 4,000 draws over classes on FSC-147 and FSCD-LVIS and over images elsewhere. A difference is called significant if its interval excludes zero.

\paragraph{Implementation details}
The density head is trained on FSC-147 for 15 epochs with AdamW, a batch size of 8, a learning rate of $2\times10^{-4}$, a weight decay of $10^{-4}$ and cosine decay after two warm-up epochs. Each prompt type has 9,257 training views, which include all whole images. Images with at least 100 objects, or with exemplars whose short side averages less than two cells of $\mathbf{M}$, are also cut into $2\times2$ overlapping tiles, as are 200 random others. A $3\times3$ grid is added for at least 200 objects or less than 1.5 cells. The remaining 498 views are the crops of a quadtree built as in Section~\ref{sec:method-tree} with $T=100$, but from the annotated points instead of the predicted density. Crops that coincide with a tile are not repeated. For FSCD-LVIS, a second head is trained in the same way on the 3,953 images of its training split. We use the SAM~3 checkpoint \texttt{facebook/sam3} in \texttt{transformers}~5.16.1. Since earlier versions of the system were also evaluated on the FSC-147 test set, we include MUCCA as a fresh test. It was released after SAM~3, and we evaluated the system on it only after fixing all thresholds.

\paragraph{Compared results}\label{sec:protocol}
The tables list only published or accepted methods, and unless noted otherwise, their results are taken from the original papers. On FSC-147 we run the official code of SAM~3, except for the text count, for which we quote the lower error reported by SAM3Count (22.89, against 30.57 in our run). For CountGD++ with text we list its strongest configuration, which adds pseudo-exemplars taken from its own predictions, exemplar images generated by GPT-5, and super-resolution. Its error is 16.55 with text only. With exemplars, its 6.43 relies on test-time normalization, and counting its boxes gives 8.10. Significance tests against CountGD++ and GeCo2 need predictions for every image, which we obtain by running their official code. We pair the predictions by image and resample the 29 original classes of each split for all methods. CountGD++ comes with its own text prompts, which put most class names in the singular and reword a few, whereas our method keeps the original names. With the prompts of CountGD++, the MAE of CountABC rises from 6.15 to 6.98 on the test set, mainly because of two images of toy bricks, and falls from 6.41 to 5.88 on the validation set. Neither change is significant. The box correction still reduces the MAE significantly, by 0.47 on the test set and by 0.48 on the validation set. Counters built on multimodal language models are not listed, although they can be more accurate. ABACUS-3B~\cite{mondal2026abacus}, for example, reports an MAE of 5.03.

\subsection{Comparison with Prior Work}\label{sec:exp-sota}

\newcommand{\printTransferTable}{%
\begin{table*}[t]
\centering
\caption{\textbf{Counting on other datasets with text prompts.} No method is trained on images of the target dataset. We list the methods with results on both CARPK and ShanghaiTech~A, ordered by year. $^{\dagger}$~marks pretrained models used without further training.}
\label{tab:cross}
\tabfont
\startResults{\textwidth}{@{\tabpad}l@{\extracolsep{\fill}}l@{\extracolsep{\fill}}r@{\extracolsep{0pt}\hspace{18pt}}r@{\extracolsep{\fill}}r@{\extracolsep{0pt}\hspace{18pt}}r@{\extracolsep{\fill}}r@{\extracolsep{0pt}\hspace{18pt}}r@{\tabpad}}{llrrrrrr}{4}
\toprule
 & & \multicolumn{2}{c}{CARPK} & \multicolumn{2}{c}{ShanghaiTech A} & \multicolumn{2}{c}{ShanghaiTech B} \\
\cmidrule{3-4}\cmidrule{5-6}\cmidrule{7-8}
Method & Venue & MAE\,$\downarrow$ & RMSE\,$\downarrow$ & MAE\,$\downarrow$ & RMSE\,$\downarrow$ & MAE\,$\downarrow$ & RMSE\,$\downarrow$ \\
\midrule
CLIP-Count~\cite{jiang2023clipcount} & MM'23 & 11.96 & 16.61 & 192.6 & 308.4 & 45.7 & 77.4 \\
CounTX~\cite{amininaieni2023countx} & BMVC'23 & 11.64 & 14.85 & 219.8 & 351.0 & \noresr & \noresr \\
CountGD~\cite{amininaieni2024countgd} & NeurIPS'24 & 3.83 & 5.41 & 141.9 & 258.0 & \noresr & \noresr \\
G-DINO~\cite{liu2024groundingdino}$^{\dagger}$ & ECCV'24 & 29.72 & 31.60 & 394.9 & 537.5 & 58.3 & 99.3 \\
CountSE~\cite{liu2025countse} & ICCV'25 & \secondScore{2.79} & \secondScore{4.20} & 129.7 & 258.3 & \noresr & \noresr \\
SAM~3~\cite{carion2026sam3}$^{\dagger}$ & ICLR'26 & 3.53 & 6.57 & 376.7 & 526.4 & 52.8 & 91.9 \\
QICA~\cite{zhang2026qica} & CVPR'26 & 6.07 & 7.82 & 140.7 & 258.3 & \noresr & \noresr \\
CountGD++~\cite{amininaieni2026countgdpp} & CVPR'26 & \textbf{2.48} & \textbf{3.74} & \secondScore{116.0} & \secondScore{234.0} & \secondScore{28.0} & \secondScore{50.0} \\
SAM3Count~\cite{owusu2026sam3count}$^{\dagger}$ & CVPRW'26 & 3.11 & 5.60 & 213.8 & 376.4 & 36.4 & 57.0 \\
\oursrow\textbf{CountABC} & Ours & 3.09 & 4.42 & \textbf{107.7} & \textbf{193.2} & \textbf{24.6} & \textbf{42.3} \\
\bottomrule
\finishResults
\tabnote{QICA uses ViT-L/14. Results quoted from later papers: CounTX and CountGD on Part~A from~\cite{zhang2026qica}; G-DINO on ShanghaiTech from~\cite{amininaieni2026countgdpp} and on CARPK from~\cite{qian2025t2icount}; SAM~3 from~\cite{owusu2026sam3count}. A dash marks an unavailable result.}
\end{table*}%
}
\putOnPage{\printTransferTable}

\newcommand{\printUnseenTable}{%
\begin{table}[t]
\centering
\caption{\textbf{Counting on FSCD-LVIS unseen} with exemplars.}
\label{tab:lvis}
\tabfont
\startResults{\linewidth}{@{\tabpad}M@{}V@{\extracolsep{\fill}}rr@{\tabpad}}{llrr}{8}
\toprule
Method & Venue & MAE\,$\downarrow$ & RMSE\,$\downarrow$ \\
\midrule
AttRPN-PB~\cite{fan2020attentionrpn} & CVPR'20 & 39.16 & 46.09 \\
C-DETR~\cite{nguyen2022fscd} & ECCV'22 & 23.50 & 35.89 \\
DAVE~\cite{pelhan2024dave} & CVPR'24 & 15.47 & 25.95 \\
GeCo~\cite{pelhan2024geco} & NeurIPS'24 & 15.26 & 28.80 \\
GeCo2~\cite{pelhan2026geco2} & AAAI'26 & 13.01 & \secondScore{23.43} \\
SAM~3~\cite{carion2026sam3} & ICLR'26 & \secondScore{11.87} & 25.36 \\
\oursrow\textbf{CountABC} & Ours & \textbf{9.34} & \textbf{19.32} \\
\bottomrule
\finishResults
\tabnote{SAM~3 is used without further training, and its boxes scored above 0.5 are counted. The other baselines are trained on FSCD-LVIS, and their results are quoted from~\cite{pelhan2026geco2}.}
\end{table}%
}
\putOnPage{\printUnseenTable}

\newcommand{\printExamplesFigure}{%
\begin{figure*}[t]
\centering
\includegraphics[width=\textwidth]{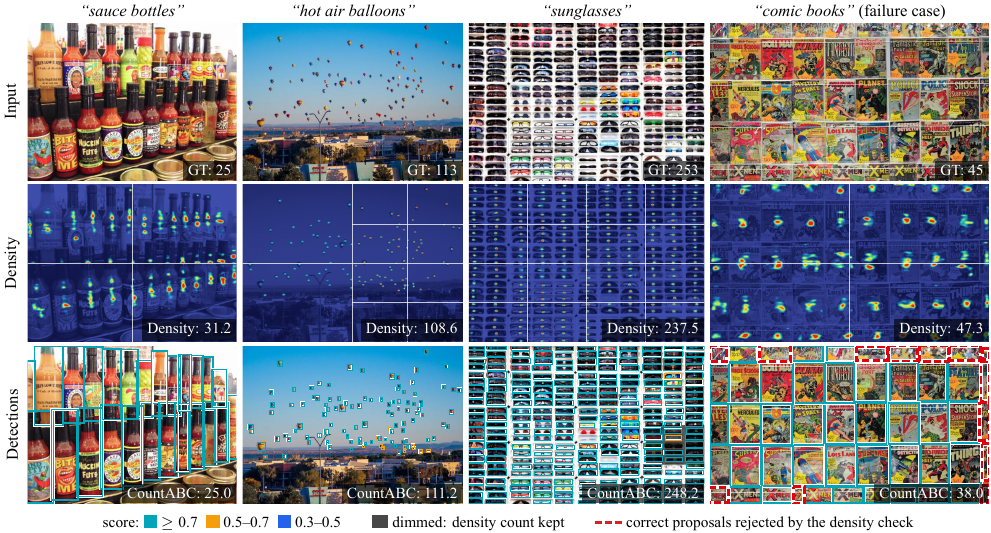}
\caption{\textbf{Examples from FSC-147 test with text prompts.} From top to bottom: input, density assembled along $\mathcal{V}_{25}$ (white lines are the cuts), and boxes in $\mathcal{B}_{100}$ with $s\ge0.3$. Dimmed leaves of $\mathcal{V}_{25}$ keep their density count, and the others use the box count. Corner labels give the true count, the density-only count on $\mathcal{V}_{25}$ and our count. The last column is a failure case. Its red boxes match missed books but were rejected by the density check and scored below 0.8. For this image FSCD-147 annotates 51 boxes, whereas the FSC-147 count is 45.}
\label{fig:qualitative}
\end{figure*}%
}
\putOnPage{\printExamplesFigure}

\paragraph{Counting}
Table~\ref{tab:main-count} compares the counting accuracy on FSC-147. With text prompts, CountABC reaches an MAE of 6.15, which is 22\% lower than that of CountSE, the best of the listed methods. With the prompts of CountGD++ it reaches 6.98, which is still below CountSE. CountGD++ has a much lower RMSE, and its difference in MAE from CountABC is not significant with either set of prompts. The low RMSE depends on commercial super-resolution of the two densest images. We ran its official code, which gives an MAE of 8.29 and an RMSE of 24.6 on the full test set, slightly better than the reported values in the table. Replacing the super-resolved crops of these two images with \fourTimes{} bicubic or original-resolution crops raises the RMSE to 95.4 and 95.5, respectively. On the remaining 1,188 images, CountGD++ does not use super-resolution. There, our MAE is 3.60 against 8.28, a difference of 4.68 [1.73, 9.10], and our RMSE is 9.8 against 24.6. If our method uses the same prompts as CountGD++, its MAE on these images is 4.16, and the difference of 4.12 is still significant.

\putInFlow{\printCountingTable}

With exemplars, CountABC reaches an MAE of 6.74 and improves on GeCo2 by 12\%. CountGD++ with test-time normalization and CoDi are more accurate, but CoDi does not return boxes. Our RMSE is high because two images account for 92\% of the squared error (Section~\ref{sec:exp-tail}).

On the validation set, which is also used to choose our thresholds, CountABC has the lowest MAE and RMSE among the listed methods with both prompts. With exemplars it reaches 5.12, CountGD 7.46 and CoDi 8.21.

\paragraph{Detection}
As shown in Table~\ref{tab:main-det}, our boxes reach the highest AP among the listed methods with both prompts, 5.6 points above PseCo with text and 2.2 points above GeCo2 with exemplars. The advantage over GeCo2 comes from magnification, since our AP on the whole image alone is 44.71. A uniform $2\times2$ grid reaches 46.03 and 47.69 AP but takes 2.5 times as long. With only 29 test classes, the gain in AP over CountGD++ is significant with exemplars but not with text, and the gain over GeCo2 is not significant.

\putInFlow{\printDetectionTable}

\paragraph{Other datasets}
Table~\ref{tab:cross} reports results on ShanghaiTech and CARPK with the head trained on FSC-147. On ShanghaiTech, CountABC obtains the lowest MAE among the listed methods on both parts, 7\% and 12\% below that of CountGD++. CountSE++~\cite{zhang2026countsepp} reports a lower error of 92.0 on Part~A, but it is trained on other crowd datasets. On CARPK, our MAE of 3.09 is slightly lower than those of SAM~3 and SAM3Count but higher than those of CountGD++ and CountSE. On PairTally, our MAE is 36.66 with text and 35.91 with exemplars, compared with 50.32 for CountGD and 47.37 for DAVE. With text, however, the whole-image density alone is better (31.46).

\putInFlow{\printTransferTable}

On FSCD-LVIS (Table~\ref{tab:lvis}), the head trained on this dataset reaches an MAE of 9.34, compared with 13.01 for GeCo2. Magnification is not needed here, and the same head is even more accurate on the whole image alone (8.72). On the view tree, its boxes reach 45.7 AP with exemplars, about the same as SAM~3 on the whole image (45.5). The FSC-147 head does not transfer well in counting, where its MAE is 17.56. In detection, it reaches 45.2 AP with exemplars, above a uniform grid with the same head (43.0). With text it reaches 39.7 AP and falls behind the grid (43.7), because the density rarely triggers a split.

\putInFlow{\printUnseenTable}

\paragraph{Qualitative results}
Figure~\ref{fig:qualitative} shows four examples. The density overestimates the number of sauce bottles, and the stable boxes correct the count from 31.2 to 25. For the balloons and the sunglasses, the density misses some objects, and the boxes raise the count towards the true value. The comic books in the last column are a failure case, which we discuss in Section~\ref{sec:exp-cross}.

\putInFlow{\printExamplesFigure}

\subsection{Ablation Study}\label{sec:exp-ablation}

\newcommand{\printAblationTable}{%
\begin{table}[t]
\centering
\caption{\textbf{Ablation on FSC-147 test.} The first row is whole-image density. Floor and downward revision form the box correction. Without the scale gate, only $\mathcal{V}_{25}$ is used.}
\label{tab:ablation}
\tabfont
\startResults{\linewidth}{@{\tabpad}l@{}c@{\extracolsep{\fill}}cccrr@{\tabpad}}{ccccrr}{7}
\toprule
\ablationPad \multicolumn{4}{c}{Component} & \multicolumn{2}{c}{MAE\,$\downarrow$} \\
\ablationRules
\ablationPad View tree & Scale gate & Floor & Downward & Text & Exemplars \\
\midrule
\ablationPad \nores & \nores & \nores & \nores & 9.58 & 8.32 \\
\ablationPad \checkmark & \nores & \nores & \nores & 6.76 & 7.44 \\
\ablationPad \checkmark & \checkmark & \nores & \nores & 6.59 & 7.21 \\
\ablationPad \checkmark & \checkmark & \checkmark & \nores & 6.42 & 7.08 \\
\ablationPad \checkmark & \checkmark & \nores & \checkmark & 6.30 & 6.84 \\
\ablationLastPad \checkmark & \checkmark & \checkmark & \checkmark & \textbf{6.15} & \textbf{6.74} \\
\bottomrule
\finishResults
\end{table}%
}
\putOnPage{\printAblationTable}

Starting from the density of the whole image, Table~\ref{tab:ablation} examines the contributions of the view tree, the scale gate and the box correction. The view tree gives the largest improvement with text, reducing the MAE from 9.58 to 6.76, and the scale gate lowers it to 6.59. The box correction, which consists of the floor and the downward revision, lowers it by a further 0.44 [0.26, 0.66] with text and 0.47 [0.29, 0.75] with exemplars. It improves 27 of the 29 test classes with either prompt. With exemplars, the total gain over whole-image density, from 8.32 to 6.74, is not significant.

\putInFlow{\printAblationTable}

Nine test images contain at least 500 objects and contribute nearly half of the remaining MAE. On the other 1,181 images, the box correction reduces the MAE from 3.75 to 3.32 with text and from 4.26 to 3.82 with exemplars.

Both parts of the correction are needed. The error increases significantly when either the floor or the downward revision is removed from the full method. Applying the rule once to the whole image instead of each region is also less accurate (6.30 and 6.86). When the box centers are mirrored horizontally, the number of boxes stays the same, but the error rises to 7.30 and 8.29, above that of density alone. The correction thus depends on where the boxes are and not only on how many there are. The restored boxes change little here (Table~\ref{tab:stage2}) and matter mainly on CARPK (Section~\ref{sec:exp-cross}).

The scale gate matters less once the boxes correct the count. Without it, the full method still reaches 6.16 and 6.77 on the FSC-147 test set, although the gate reduces the validation MAE by 0.19 and 0.14. It is more useful on datasets where the tree overcounts. On FSCD-LVIS with the FSC-147 head, it lowers the MAE from 19.37 to 18.14 with text and from 18.68 to 17.56 with exemplars, and on PairTally it brings smaller but still significant gains of 0.82 and 0.32. On ShanghaiTech and CARPK the density undercounts, and the gate increases the error.

Replacing the tree by a uniform $2\times2$ grid with a similar number of views increases the MAE of the full method by 1.15 [0.45, 2.42] with text and makes no significant difference with exemplars. Verifying the boxes on the finer density of $\mathcal{V}_{25}$ instead of $\mathcal{V}_{100}$ does not help either and increases the validation MAE by 0.07 and 0.11.

We further compare Eq.~\eqref{eq:region-rule} with two rules that choose between density and boxes by crowdedness, using the same tree and the same boxes but no scale gate. The first takes the box count in leaves with low density and the density elsewhere. The second follows RAZNet~\cite{liu2019raznet} and averages the two in uncrowded leaves. Even with thresholds tuned on the validation set, both stay within 0.04 MAE of density alone. With both prompts, our rule is better by about 0.6.

To examine the robustness of the method, we train the density head with five random seeds and keep all thresholds fixed. The gain of the box correction is $0.45\pm0.02$ with text and $0.44\pm0.02$ with exemplars (mean and standard deviation), and it is significant for every seed. The full method reaches $6.14\pm0.20$ and $5.96\pm0.87$. The head used in all tables gives 6.74 with exemplars, which is worse than the average over the seeds. When the acceptance threshold $\tau_{\text{acc}}$ varies between 0.3 and 0.7, the validation MAE stays within 6.40--6.46 with text and 5.11--5.24 with exemplars.

\subsection{Comparison of Box Selection Rules}\label{sec:exp-coupling}

\newcommand{\printSelectionTable}{%
\begin{table}[t]
\centering
\caption{\textbf{Comparison of box selection rules} (MAE on FSC-147 test, AP on FSCD-147 test). Explain-away decoding always uses $\tau_{\text{acc}}=0.5$, and the other rules are tuned on the validation set, separately for AP and MAE. All rows use the scale gate. CountABC adds the restored boxes to explain-away decoding.}
\label{tab:stage2}
\tabfont
\startResults{\linewidth}{@{\tabpad\extracolsep{\fill}}lrrrr@{\tabpad}}{lrrrr}{8}
\toprule
 & \multicolumn{2}{c}{Text} & \multicolumn{2}{c}{Exemplars} \\
\cmidrule{2-3}\cmidrule{4-5}
Box selection & AP\,$\uparrow$ & MAE\,$\downarrow$ & AP\,$\uparrow$ & MAE\,$\downarrow$ \\
\midrule
Density only & \noresr & 6.59 & \noresr & 7.21 \\
\midrule
\multicolumn{5}{@{\tabpad}l}{\textit{Overlap only}} \\
NMS & 45.75 & 6.55 & 48.82 & 7.62 \\
NMS, smaller-box overlap & 44.79 & 6.28 & 48.51 & 7.12 \\
Soft-NMS~\cite{bodla2017softnms} & 45.91 & 6.36 & 48.80 & 7.11 \\
\midrule
\multicolumn{5}{@{\tabpad}l}{\textit{Guided by density}} \\
Density support + NMS & 46.03 & 6.29 & 48.77 & 6.87 \\
NMS + density limit & \secondScore{46.79} & 6.35 & 48.95 & 7.02 \\
Density energy~\cite{rodriguez2011density} & \textbf{46.80} & \textbf{6.14} & \secondScore{48.99} & 6.90 \\
Explain-away & 46.76 & 6.20 & 48.98 & \secondScore{6.80} \\
\oursrow\textbf{CountABC} & 46.77 & \secondScore{6.15} & \textbf{49.01} & \textbf{6.74} \\
\bottomrule
\finishResults
\end{table}%
}
\putOnPage{\printSelectionTable}

\newcommand{\printDatasetsTable}{%
\begin{table*}[t]
\centering
\caption{\textbf{Effect of the box correction on each dataset.} The density bias is the mean signed error of the density count, so a positive value means overcounting. The gain is the MAE of density alone minus the MAE of CountABC, and $^{*}$~marks a significant difference.}
\label{tab:datasets}
\tabfont
\startResults{\textwidth}{@{\tabpad}l@{\extracolsep{\fill}}r@{\extracolsep{\fill}}r@{\extracolsep{0pt}}w{r}{70pt}@{}w{r}{70pt}@{}w{r}{70pt}@{\extracolsep{\fill}}r@{\hspace{10pt}}}{lrrrrrr}{5}
\toprule
 & & \multicolumn{4}{c}{MAE\,$\downarrow$} & \\
\cmidrule{3-6}
Dataset & Density bias & Density & Boxes & No restoration & CountABC & Gain\,$\uparrow$ \\
\midrule
\multicolumn{7}{@{\tabpad}l}{\textit{Text prompts}} \\
FSC-147 & $-$2.7 & 6.59 & 20.83 & 6.20 & 6.15 & +0.44\sigMark{} \\
ShanghaiTech A & $-$108.1 & 111.64 & 287.43 & 108.77 & 107.74 & +3.90\sigMark{} \\
ShanghaiTech B & $-$14.9 & 24.90 & 42.89 & 24.44 & 24.65 & +0.25 \\
CARPK & $-$5.0 & 5.07 & 3.31 & 6.04 & 3.09 & +1.97\sigMark{} \\
PUCPR+ & $-$1.6 & 2.15 & 3.72 & 2.56 & 2.57 & $-$0.42 \\
SKU-110K & +95.7 & 95.85 & 27.27 & 92.47 & 92.68 & +3.17\sigMark{} \\
MUCCA & +8.9 & 11.28 & 8.82 & 10.88 & 10.77 & +0.52\sigMark{} \\
PairTally & +19.4 & 36.80 & 55.35 & 36.72 & 36.66 & +0.14\sigMark{} \\
FSCD-LVIS & +7.8 & 18.16 & 18.77 & 18.16 & 18.14 & +0.02 \\
\midrule
\multicolumn{7}{@{\tabpad}l}{\textit{Visual exemplars}} \\
FSC-147 & +1.6 & 7.21 & 11.59 & 6.80 & 6.74 & +0.47\sigMark{} \\
PairTally & +23.8 & 35.10 & 32.28 & 35.72 & 35.91 & $-$0.81\sigMark{} \\
FSCD-LVIS & +9.1 & 17.57 & 13.00 & 17.60 & 17.56 & +0.01 \\
FSCD-LVIS$^{\S}$ & +2.0 & 9.38 & 12.36 & 9.33 & 9.34 & +0.04 \\
\bottomrule
\finishResults
\tabnote{``Boxes'' counts our boxes scored at least 0.5, and ``No restoration'' omits the restored boxes. Density alone uses the same views and scale gate as CountABC. Gains are computed before rounding. The MAE on MUCCA is averaged over image--category pairs. $^{\S}$~Density head trained on FSCD-LVIS. All other rows use the head trained on FSC-147.}
\end{table*}%
}
\putOnPage{\printDatasetsTable}

We now fix the views and the readout and change only the rule that selects boxes within a view. Table~\ref{tab:stage2} lists the main alternatives. Besides NMS, NMS with overlap measured relative to the smaller box and Soft-NMS~\cite{bodla2017softnms}, we test two simple rules that use density. Density support evaluates Eq.~\eqref{eq:explain-away} on the original density without removing explained objects and then applies NMS. The density limit keeps at most as many boxes in a view as its density count. The closest earlier rule is that of Rodriguez et al.~\cite{rodriguez2011density}. We adapt it to our density. With $x_i=1$ if box $i$ is kept and $x_i=0$ otherwise, it minimizes the energy
\begin{equation}
E(\mathbf{x})=\frac{\beta}{\|G_\sigma\|^2}\,\Big\|\mathbf{D}^{(v)}-\sum_i x_iG_i\Big\|^2-\sum_i(s_i-s_0)\,x_i,
\label{eq:energy}
\end{equation}
where $G_i$ is the kernel $G_\sigma$ centered on box $i$, $s_0$ is a score offset and $\beta$ balances the two terms. The first term measures how far the kept boxes are from explaining the density, and the second favors confident boxes. Boxes are added one at a time, each time the one that lowers the energy most, until none lowers it further. Two boxes with high overlap cannot both be kept. The parameters of these rules are tuned on the validation set. DIoU-NMS~\cite{zheng2020diou} and Adaptive NMS~\cite{liu2019adaptivenms} perform like NMS and are omitted from the table.

\putInFlow{\printSelectionTable}

None of the rules based on overlap improves significantly on density alone with both prompts. All rules in the table that check the boxes against density do, and explain-away decoding reduces the MAE by about 0.4 in either case. Density support alone already provides about 80\% of this gain. Most of the benefit thus comes from checking the boxes at all, while removing the explained density adds a smaller gain and raises the AP. Restoring confident boxes lowers the MAE slightly further. With text, NMS on the smaller box comes close in MAE, but its AP is 2.0 points lower. If the readout thresholds are also retuned for every rule, NMS reaches 6.44 with text and 7.06 with exemplars and NMS on the smaller box reaches 6.31 and 7.05, while explain-away decoding stays ahead at 6.19 and 6.81.

On FSC-147, the density energy is on par with explain-away decoding. Its AP is almost the same, and its MAE is 0.06 lower with text and 0.10 higher with exemplars. Both rules check whether a box explains density that is not yet accounted for, and on this dataset the check appears to matter more than the choice of decoder. We use explain-away decoding because it needs only a single pass and the same threshold serves counting and detection, while the energy is tuned to different parameters for the two. The energy has one advantage, since it can accept a very confident box even where no density is left. We add this ability to explain-away decoding through the restored boxes.

\subsection{When the Correction Helps and When It Fails}\label{sec:exp-cross}

\newcommand{\printScaleFigure}{%
\begin{figure}[t]
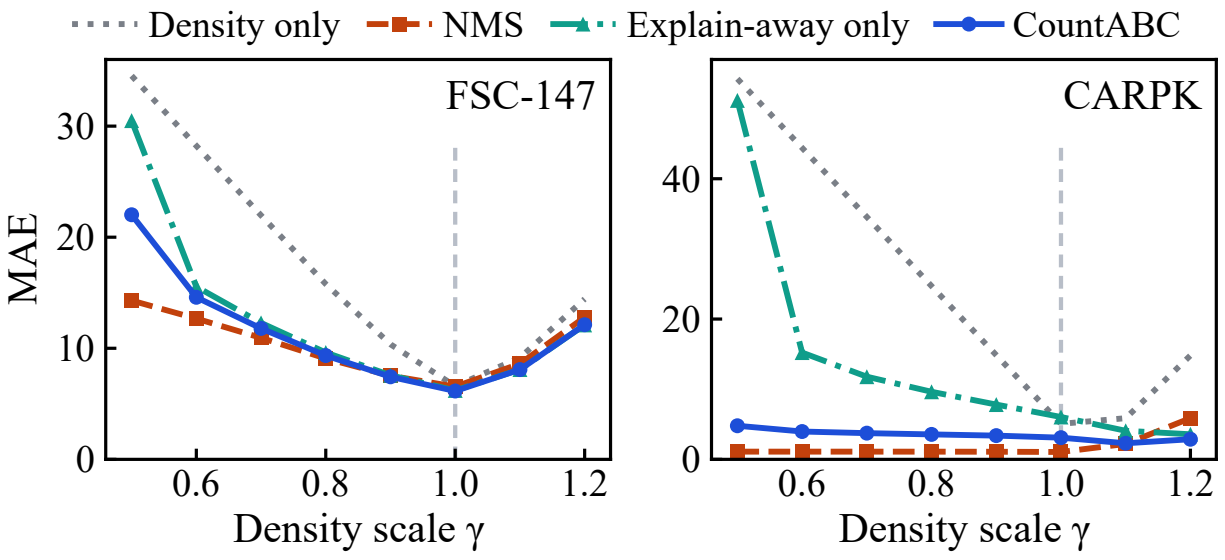

\centering
\scaleChart
\caption{\textbf{Effect of the density scale} on FSC-147 and CARPK with text prompts. Every density map is multiplied by $\gamma$ while the views stay fixed. NMS is set as in Table~\ref{tab:stage2}, and ``Explain-away only'' omits the restored boxes.}
\label{fig:scale}
\end{figure}%
}
\putOnPage{\printScaleFigure}

Table~\ref{tab:datasets} shows the effect of the box correction on every dataset, with all thresholds unchanged. Compared with density alone on the same views, seven of the thirteen settings improve significantly, one becomes significantly worse, and the other five show no significant change. Gains occur at either sign of the density bias, but how the result compares with the boxes depends on it. On FSC-147, ShanghaiTech and CARPK, where the density is roughly right or misses objects, the corrected count is more accurate than the density or the boxes alone. PUCPR+, where the density is also slightly low, is an exception. Counting the boxes alone is more accurate than CountABC in four settings, namely on SKU-110K, on MUCCA, and on PairTally and FSCD-LVIS with exemplars and the FSC-147 head. The density overcounts in all four, by 9 to 96 objects per counting query on average, and the readout recovers little of this excess because it lowers a count only in stable leaves.

\putInFlow{\printDatasetsTable}

The view tree is more sensitive to this bias. On FSC-147, ShanghaiTech, CARPK and PUCPR+, the density of the whole image counts too few objects, and the full method improves on it, for example from 7.63 to 3.09 on CARPK. On SKU-110K, PairTally and FSCD-LVIS, the FSC-147 head already counts too many. Magnification tends to add to this excess, and the whole-image density remains more accurate. On SKU-110K, its MAE is 34.5. The tree raises it to 95.9, and the box correction brings it back only to 92.7. A single view is thus safer on such data.

We introduced the restored boxes after observing the errors on CARPK, so this dataset is not an independent test of them. SKU-110K, MUCCA and the FSCD-LVIS head played no part in their design. There, restoring boxes lowers the MAE on MUCCA from 10.88 to 10.77 and changes the other two by less than 0.3\%.

On ShanghaiTech, the view tree contributes more than the boxes. It reduces the MAE from 161.8 to 111.6 on Part~A and from 36.8 to 24.9 on Part~B. The position of the boxes also matters least here. Mirroring the box centers significantly increases the error in the other eleven settings, but not on Part~B, and on Part~A it even lowers the MAE to 104.7. The density there misses more than 100 people per image on average, and even mirrored boxes make up for some of them.

\paragraph{Self-confirming errors on CARPK}
We first study the density check on its own, without restored boxes. The downward revision assumes that a box count is reliable if it does not change with the confidence threshold. In the stable leaves of the FSC-147 validation set in which the density exceeds the number of boxes, replacing the density by the box count reduces the mean error from 0.86 to 0.70 with text and from 0.98 to 0.78 with exemplars. In unstable leaves that meet the other conditions for lowering, the same replacement more than doubles the error. Stability is therefore a useful criterion on FSC-147. However, it only describes the boxes that survive the density check and cannot reveal objects whose boxes have been rejected.

This is what happens on CARPK, where the density already undercounts the cars. Without the scale gate, the floor reduces the MAE from 4.41 to 3.14, but the downward revision then raises it to 5.96. We match the boxes to the annotated cars in the stable leaves and find that about half of the 3,583 missed cars had been proposed by the detector and were rejected because too little density remained. The boxes that survive agree across thresholds and seem to confirm the low count. The last column of Fig.~\ref{fig:qualitative} shows the same error on FSC-147. The density of the whole image is 39.1 for 45 comic books, correct boxes are rejected, and the nearly correct density count of 47.3 on the view tree falls to 35. Three restored boxes raise it only to 38.

\paragraph{Effect of the density scale}
To measure how far the verification depends on the density, we multiply every density map by a factor $\gamma$ and keep the views fixed (Fig.~\ref{fig:scale}). On FSC-147, the box correction improves on density alone for all factors between 0.5 and 1.2. Compared with boxes selected by NMS, the full method is better for $\gamma\ge1$, similar at 0.8 and 0.9, and worse below. On CARPK, the error of explain-away decoding alone grows quickly as the density decreases, whereas the restored boxes keep the MAE of the full method between 2.3 and 4.8. NMS is still better up to $\gamma=1$, where its MAE is 1.05. The views, the boxes and the readout thus work well on this dataset, and most of the remaining error comes from the density check. NMS is not safer in general, however. It is significantly worse than density alone on ShanghaiTech~B, PUCPR+, SKU-110K and PairTally with exemplars, whereas this holds for CountABC only on the last.

\putInFlow{\printScaleFigure}

The other density rules of Table~\ref{tab:stage2} lead to the same conclusion. With unchanged parameters, density support and the density limit both give an MAE of 5.30 on CARPK and are no better than density alone, which gives 5.07. Under these rules, as under explain-away decoding, a box is lost when density is missing, however confident the detector is. The density energy instead weighs the score against the density. It can accept a box scored above 0.75 even where no density is left, and it reaches an MAE of 2.98. The restored boxes have the same effect on explain-away decoding.

\paragraph{Similar categories}
The opposite error occurs when an image contains two similar categories. On such images of PairTally, the density with exemplars overcounts by 50 objects on average. Boxes on the wrong category then raise the count further, and the downward revision recovers less than a third of this increase. On PairTally as a whole, the correction thus raises the MAE with exemplars from 35.10 to 35.91. The density also overcounts heavily on some mixed images of MUCCA, where the boxes are much more accurate.

\subsection{Other Detectors}\label{sec:exp-backbones}

To examine whether the correction carries over to other backbones, we train density heads on the frozen features of four further detectors and repeat the text experiment on FSC-147. For this comparison we use $T=50$ for counting, omit the scale gate, and choose the readout thresholds of each detector on the validation set. Under this protocol the box correction reduces the MAE by 0.30 [0.11, 0.46] on SAM~3. It brings no improvement on Grounding DINO-B~\cite{liu2024groundingdino} and MM-Grounding DINO-L~\cite{zhao2024mmgroundingdino}, where the MAE changes by $+0.20$ and $+0.09$. On CountGD~\cite{amininaieni2024countgd} the gain of 0.23 is not significant. On OWLv2~\cite{minderer2023owlv2} it is 1.04, but the density head itself is poor there, with an MAE of 33.32. On Grounding DINO-B, the floor raises the MAE by 0.18 and the downward revision by another 0.02, and neither change is significant. The view tree does not consistently improve the AP of these detectors either.

The stability criterion itself remains informative with other detectors. We repeat the leaf analysis of Section~\ref{sec:exp-cross} on the test set with the thresholds of this comparison. To compare leaves of similar density, we divide them into five density ranges, split at 5, 10, 20 and 50 objects, and weight the ranges by their number of stable leaves. On SAM~3, both Grounding DINO models and CountGD, replacing the density by the box count does significantly more harm in unstable leaves than in stable ones, by 1.8 to 8.8 objects per leaf. We draw no conclusion from OWLv2, where the density head is poor and the difference is not significant. Within the stable leaves, however, the replacement brings no significant gain on any detector, including SAM~3. Stability therefore screens out harmful reductions but does not guarantee an improvement. It is also rare with the two Grounding DINO models, where only 6\% to 7\% of the leaves that meet the other conditions are stable, against 32\% for SAM~3.

\subsection{Dense Images and Runtime}\label{sec:exp-tail}

Nine test images contain at least 500 objects. They account for 99\% of our squared error with text and for 86\% with exemplars, which explains the high RMSE in Table~\ref{tab:main-count}. With text, a single image with 3,701 markers dominates. The markers are too small to be detected even after magnification, and the density reaches only 1,179. With exemplars, the largest error comes from an image with 2,560 studs of toy bricks, which the magnified views overcount. In another image the exemplars mark single studs, while the annotation counts 13 bricks. CountABC returns 1,017 and GeCo2 857.

On an RTX~3090, detection takes 0.41~s per image with text and 0.42~s with exemplars. This is 40\% of the time of a uniform $2\times2$ grid, because a single view suffices for 84\% of the images. Counting uses the deeper tree and is slower than the grid, with 1.4~s on average and 4.3~s at the 95th percentile. Stage~III takes less than 1~ms. Peak memory is 8.6~GB.

\section{Conclusion}\label{sec:conclusion}

We have presented CountABC, a method that corrects a density count with detected boxes. The density guides the magnification of crowded regions and verifies the boxes. The selected boxes raise the count wherever they outnumber the density and lower it only where their number is stable. This correction significantly reduces the counting error on FSC-147, with both text prompts and visual exemplars, and on several other datasets without any change of thresholds.

Our experiments show when boxes can correct a density count. They should be checked against the density first, but a very confident box should count even where the density has missed the object. The corrected count then tends to be better than either cue alone where the density is roughly right or too low. Where the density counts far too many objects, too few regions are stable enough to bring the count down, and a single view or the boxes alone can be the better estimate. Recognizing such images at test time remains open.

The method has several limitations. The benefit of the correction is established only for SAM~3, and not for the other detectors we tested. When an image contains two similar categories, an explicit exclusion prompt~\cite{amininaieni2026countgdpp,huang2026countex} may be needed to separate them. Images with thousands of objects remain unsolved, and crowded datasets such as ShanghaiTech and CARPK require 14 to 23 views per image.

\end{document}